\documentclass[runningheads]{llncs}
\usepackage[year=2026]{eccv}
\usepackage{eccvabbrv}
\usepackage{graphicx}
\usepackage{booktabs}
\usepackage{amsmath}
\usepackage{hyperref}
\usepackage[capitalize]{cleveref}

\begin{document}

\title{Ensemble Detectors with Domain-Adaptive Post-Processing for Sim2Real Roadside LiDAR Object Detection}
\titlerunning{Sim2Real LiDAR Detection on LUMPI}

\author{Nithisha Venkatesh\inst{1} \and Ajayaditya Lokchandra\inst{2}}
\authorrunning{N.~Venkatesh and A.~Lokchandra}
\institute{Department of Artificial Intelligence and Data Science, Kumaraguru College of Technology, Coimbatore, India \and
Department of Mechatronics Engineering, Kumaraguru College of Technology, Coimbatore, India}

\maketitle

\begin{abstract}
We describe our third-place solution to the UrbanTwin Sim2Real LiDAR Challenge (LUMPI track) of the ECCV 2026 DriveX Grand Challenge. The task is to generate realistic synthetic roadside LiDAR point clouds and to train a 3D object detector exclusively on synthetic data that generalizes to real frames. Our detection pipeline combines (i) synthetic training data whose object geometry is rescaled to real-world class statistics, (ii) a four-model ensemble of PointPillars and SECOND detectors fused with per-class weighted box fusion, and (iii) domain-adaptive post-processing consisting of per-class box calibration and point-count filtering, both fitted on the public real training split. The system reaches 0.1183 3D mAP@0.5 on the held-out real test frames. We release code, configurations and checkpoints.
\end{abstract}

\section{Introduction}
Roadside LiDAR sensors provide an elevated, occlusion-reduced view of intersections, but annotated real data for this setting is scarce. The UrbanTwin LUMPI challenge~\cite{drivex2026}, built on the UrbanTwin digital-twin work~\cite{shahbaz2025urbantwin,shahbaz2026urbantwin,shahbaz2026hifidelity}, asks whether detectors trained purely on simulated data can transfer to the real Leibniz University Multi-Perspective Intersection (LUMPI) dataset~\cite{busch2022lumpi}. Submissions are scored on two components: 3D detection on held-out real frames (60\%) and the realism of submitted synthetic point clouds (40\%), measured by Chamfer distance, MMD, EMD and Fr\'echet point-cloud distance~\cite{achlioptas2018learning,flamary2021pot}. A public split of 217 annotated real frames may be used for domain adaptation, but all detector weights must be trained on synthetic data only.

Our approach addresses the main sources of the domain gap we observed: systematic differences between simulated and real object sizes, the limited robustness of any single detector, and residual box biases that remain after training. Our contributions are:
\begin{itemize}
\item a class-wise geometry rescaling of synthetic objects to real median dimensions;
\item a four-model ensemble with per-class fusion weights;
\item lightweight post-processing (box calibration and point-count floors) fitted only on the public real split.
\end{itemize}

\section{Method}

\subsection{Synthetic Data and Geometry Alignment}
We simulate the K\"onigsworther Platz intersection in Hannover in CARLA~\cite{dosovitskiy2017carla} with five Pandar-64-equivalent sensors that mirror the real LUMPI setup (64 channels, $+15^\circ/-25^\circ$ vertical field of view, $0.2^\circ$ horizontal resolution, 200\,m range). Point clouds from all sensors are merged, giving roughly 220k points per frame. We refer to this raw output as \texttt{lumpi\_v1}.

CARLA's default actor dimensions deviate systematically from real road users. We therefore measure per-class median box dimensions on the 217 public real frames and on the synthetic data and compute their ratios (\cref{tab:ratios}). For every synthetic object, the points inside its box are scaled about the box bottom centre, preserving ground contact, and the label dimensions are updated. The result is the dataset \texttt{lumpi\_v3}. The Motorcycle ratios rest on only nine real instances and should be considered unreliable.

\begin{table}[t]
\centering
\caption{Geometry rescaling ratios (real median / synthetic median).}
\label{tab:ratios}
\begin{tabular}{lccc}
\toprule
Class & Length & Width & Height \\
\midrule
Car & 1.23 & 1.33 & 1.41 \\
Person & 1.00 & 1.03 & 1.19 \\
Bicycle & 1.51 & 1.69 & 1.48 \\
Motorcycle$^\dagger$ & 1.12 & 1.21 & 1.52 \\
Bus & 0.81 & 0.73 & 0.81 \\
Truck & 1.04 & 1.02 & 0.95 \\
Van & 0.86 & 1.19 & 0.88 \\
\bottomrule
\multicolumn{4}{l}{\footnotesize $^\dagger$ measured from 9 real instances.}
\end{tabular}
\end{table}

\subsection{Detectors}
All detectors are trained with OpenPCDet~\cite{openpcdet2020} on synthetic data only, using $x,y,z$ coordinates as point features and eight classes (Person, Car, Bicycle, Motorcycle, Bus, Truck, Van, Unknown). \Cref{tab:models} lists the four ensemble members. The PointPillars~\cite{lang2019pointpillars} models use a $\pm 39.68$\,m range with $0.16$\,m pillars. The SECOND~\cite{yan2018second} model uses a $\pm 51.2$\,m range with $0.16 \times 0.16 \times 0.2$\,m voxels. Anchors for the model trained on rescaled data use real median sizes; the other models use the corresponding synthetic sizes. All models are trained with Adam and a one-cycle schedule (peak learning rate $3\times10^{-3}$, batch size 4).

\begin{table}[t]
\centering
\caption{Ensemble members.}
\label{tab:models}
\begin{tabular}{llll}
\toprule
ID & Architecture & Training data & Epochs (released) \\
\midrule
v1 & PointPillars & \texttt{lumpi\_v1} & 30 (30) \\
v4 & PointPillars & \texttt{lumpi\_v1} & 30 (30) \\
v5 & SECOND & \texttt{lumpi\_v1} & 50 (38) \\
v3 & PointPillars & \texttt{lumpi\_v3} (rescaled) & 30 (30) \\
\bottomrule
\end{tabular}
\end{table}

\subsection{Inference and Ensemble Fusion}
\textbf{Per-class emission.} Instead of multi-class NMS, we emit predictions per class with score threshold 0.01 and per-class NMS at IoU 0.01, keeping at most 500 boxes per class. This prevents frequent classes from suppressing rare ones.

\textbf{Weighted box fusion.} Per class, the predictions of the four members are fused with weighted box fusion~\cite{solovyev2021wbf} at 3D IoU 0.55. Boxes are sorted by score times member weight and clustered greedily. Cluster geometry is the confidence-weighted mean, with headings aligned modulo $\pi$ before averaging. The fused score is the weighted score sum normalized by the total member weight. Per-class weights (\cref{tab:weights}) favour v3 for Person and Car, where its rescaled training domain localizes best. Truck and Van predictions in the final submission are taken from a single-model v4 run, which scored higher on these classes.

\begin{table}[t]
\centering
\caption{Per-class ensemble weights.}
\label{tab:weights}
\begin{tabular}{lcccc}
\toprule
Class & v1 & v4 & v5 & v3 \\
\midrule
Person, Car & 1 & 1 & 1 & 3 \\
Bicycle, Motorcycle & 1 & 1 & 1 & 2 \\
Bus & 1 & 1 & 1 & 1 \\
Truck, Van & 1 & 1 & 1 & 0.5 \\
\bottomrule
\end{tabular}
\end{table}

\textbf{Box calibration.} For each class with at least 25 matched pairs on the public real split, we fit scale factors $(s_l, s_w, s_h)$ and a vertical offset $z_\text{off}$ that maximize the mean 3D IoU of matched prediction--ground-truth pairs, using Nelder--Mead. Scaling is applied about the box bottom. The calibration is refitted on the fused ensemble output; \cref{tab:calib} lists the parameters of our submission.

\textbf{Point-count floors.} For each class, we count real LiDAR points inside every calibrated prediction and discard predictions with fewer points than the first percentile of point counts among true positives on the public split.

\begin{table}[t]
\centering
\caption{Per-class calibration parameters of the submitted ensemble.}
\label{tab:calib}
\begin{tabular}{lcccc}
\toprule
Class & $s_l$ & $s_w$ & $s_h$ & $z_\text{off}$ (m) \\
\midrule
Person & 1.011 & 1.135 & 0.998 & +0.251 \\
Car & 1.049 & 1.060 & 1.075 & 0.000 \\
Bicycle & 1.034 & 1.164 & 0.887 & +0.202 \\
Bus & 0.951 & 1.076 & 1.110 & 0.000 \\
Truck & 1.091 & 1.072 & 1.003 & 0.000 \\
Van & 1.045 & 1.210 & 0.885 & +0.270 \\
\bottomrule
\multicolumn{5}{l}{\footnotesize Motorcycle: fewer than 25 matched pairs, left uncalibrated.}
\end{tabular}
\end{table}

\subsection{Synthetic Point-Cloud Realism}
For the realism component, raw CARLA frames are post-processed in two steps: (i) a global affine transform that matches the mean and full covariance of the synthetic points to real frames, which directly targets the Fr\'echet point-cloud distance, and (ii) occupancy resampling, in which space is divided into $6\times6\times6$\,m voxels and synthetic points are resampled so that per-voxel occupancy matches the real data. Fitted on the 217-frame public split, this pipeline scores 0.5927 on the challenge's realism metric.

\section{Results}

\textbf{Test results.} \Cref{tab:server} reports the server-measured detection results of our final submission on the held-out real frames. Car and Person dominate the score. Bus, Van and Motorcycle remain close to zero, reflecting both their scarcity in the real data and the larger simulation gap for these classes.

\begin{table}[t]
\centering
\caption{Server-measured per-class 3D AP@0.5 (R40) on the held-out real test frames.}
\label{tab:server}
\begin{tabular}{lrrr}
\toprule
Class & AP & \#GT & \#Pred \\
\midrule
Car & 0.6112 & 1{,}258 & 5{,}964 \\
Person & 0.1546 & 512 & 7{,}641 \\
Truck & 0.0255 & 192 & 1{,}511 \\
Bicycle & 0.0231 & 82 & 4{,}229 \\
Van & 0.0130 & 79 & 2{,}110 \\
Bus & 0.0000 & 25 & 459 \\
Motorcycle & 0.0006 & 27 & 33{,}912 \\
\midrule
Mean & 0.1183 & 2{,}175 & 55{,}826 \\
\bottomrule
\end{tabular}
\end{table}

\textbf{Component analysis.} \Cref{tab:ablation} breaks down the contribution of each stage on the 217 public real frames, using the released checkpoints and configurations. Calibration and point-count floors are fitted on the same frames, so these numbers are in-sample and optimistic; the gap to the test score (0.1183) reflects this. Every member benefits from calibration and filtering. The ensemble improves over the best single model by about 0.03 mAP at each stage, mainly through Bicycle (0.24 vs.\ 0.13 for v3) and Truck (0.18 vs.\ 0.10), while Person and Car stay close to v3.

\begin{table}[t]
\centering
\caption{3D mAP@0.5 (R40) on the 217 public real frames (in-sample for calibration and floors).}
\label{tab:ablation}
\begin{tabular}{lccc}
\toprule
Model & Per-class emission & + calibration & + point floors \\
\midrule
v1 PointPillars & 0.0624 & 0.0757 & 0.0926 \\
v4 PointPillars & 0.0846 & 0.1121 & 0.1236 \\
v5 SECOND & 0.0913 & 0.1195 & 0.1330 \\
v3 PointPillars (rescaled) & 0.1380 & 0.1470 & 0.1553 \\
\midrule
4-model ensemble & 0.1717 & 0.1786 & 0.1841 \\
\bottomrule
\end{tabular}
\end{table}

\section{Conclusion}
Geometry rescaling, a small heterogeneous ensemble and inexpensive post-processing fitted on the public real split together produce a detector trained purely on synthetic data that reaches 0.1183 3D mAP@0.5 on real roadside LiDAR. The large gap between in-sample and test performance, and the near-zero AP for rare vehicle classes, indicate that the remaining Sim2Real gap lies mostly in object appearance and class balance rather than in box geometry. Code, configurations and checkpoints are available at\\
\url{https://github.com/NithishaVenkatesh/urban-finals}\\
{\small\url{https://huggingface.co/Nithiishaa/urbantwin-lumpi-checkpoints}}

\bibliographystyle{splncs04}
\bibliography{lumpi}

\end{document}